\documentclass{article}

\usepackage[preprint]{neurips_2025}

\usepackage[utf8]{inputenc}
\usepackage[T1]{fontenc}
\usepackage{hyperref}
\usepackage{url}
\usepackage{booktabs}
\usepackage{amsmath}
\usepackage{amsfonts}
\usepackage{nicefrac}
\usepackage{microtype}
\usepackage{xcolor}
\usepackage{graphicx}
\usepackage{tikz}
\usetikzlibrary{arrows.meta,positioning}

\newcommand{\ms}{\,ms}
\newcommand{\mj}{\,mJ}

\title{Accuracy within a Millisecond:\\Hybrid Memory-Based and Neural Next-Token Prediction on One CPU Core}

\author{Antal van den Bosch \\
  Utrecht University \\
  \texttt{a.p.j.vandenbosch@uu.nl}}

\begin{document}
\maketitle

\begin{abstract}
We ask how accurate a next-token predictor can be when it may spend at most one
millisecond per token on a single CPU core. Our answer is a hybrid of two
memories and a very small neural network. The first memory is a decision tree
over the four preceding tokens. The second is a nearest-neighbour search over
83.7 million hidden states of a frozen 14-million-parameter transformer, each
stored with the token that followed it. The transformer's output layer is applied
only to the few dozen candidate tokens that the memories propose. Timed end to
end on one core, the hybrid predicts the next token with an accuracy of 0.333 at
0.76\ms{} and 48\mj{} per token. The same transformer run as a plain language
model reaches 0.251 at 1.19\ms{} and 74\mj; a model five times its size reaches
0.295 at 7.8\ms. Restricting that transformer's output layer with a trained
screening model is faster still, 0.42\ms, but cannot be more accurate than the
plain model (0.247). Dropping the millisecond bar, hybrids around larger
encoders reach 0.351 at 1.6\ms{} and 0.366 at 4.5\ms, each more accurate, faster
and cheaper in energy than its own encoder. Accuracy grows steadily with the
amount of text in the memories while time per token stays flat. The gain
does not carry over to benchmarks of grammatical
knowledge or text inference, where the hybrid follows its encoder; we report
these limits alongside the gains.
\end{abstract}

\section{Introduction}

Language models are usually made faster by making hardware work harder: larger
batches, more accelerators, lower numerical precision. We take the opposite
starting point. We fix a hard budget, one millisecond per generated token on a
single core of a server CPU, and ask how much predictive quality fits inside it.
The budget is deliberately austere. One core, one token at a time, no batching:
this is the setting of a text predictor on a laptop, an embedded device or a
shared server. In these limited settings a neural language model is at its
weakest, because every token requires a full pass through its weights.

Memory-based language models have the opposite cost profile. They store
training examples and predict by lookup, so the cost of a prediction is a few
memory accesses. %
The IGTree model of \citet{vandenbosch2025olifant} predicts the next token from
the four preceding tokens in about 0.02\ms{} on one core. Its weakness is its
window: four tokens cannot carry topic, syntax at a distance, or the beginning
of the sentence when predicting tokens further on.

To counter that disadvantage, we combine neural and memory-based language modelling. 
A small frozen transformer with 14 million parameters
\citep{biderman2023pythia} reads the text and produces one hidden state per
token. That state is used as the search key in a datastore of 83.7 million
earlier states, each stored with the token that followed it, in the manner of
the nearest-neighbour language model of \citet{khandelwal2020generalization}.

Together, the four-token tree and the retrieved neighbours each propose candidate tokens,
and the transformer's output layer scores only those candidates. The expensive
part of a small language model, the product of the hidden state with a
vocabulary-sized output matrix, is thereby reduced to a few dozen rows.

Our contributions are the following.
\begin{itemize}
\item A hybrid next-token predictor that reaches a next-token prediction accuracy 
of 0.333 within a
budget of one millisecond per token on one CPU core (0.76\ms, measured end to
end). It is 8.2 points more accurate than the transformer it is built around,
while 36\% faster and 35\% cheaper in energy, and more accurate than a plain
transformer five times that size which takes ten times as long
(Section~\ref{sec:subms}).
\item A baseline that separates speed from accuracy. A trained screening model
that restricts the same transformer's output layer \citep{chen2018screen}
meets the budget, at 0.42\ms, but stays just below the
plain transformer's accuracy
(Section~\ref{sec:subms}).
\item %
Beyond the millisecond bar, %
accuracy keeps growing with the amount of text in
the memories while time per token stays constant (Section~\ref{sec:beyond}).
\item Energy per token for every system, measured with the processor's energy
counter (Section~\ref{sec:energy}).
\item A sober account of where the memories do not help. On benchmarks of
grammatical knowledge, reading comprehension and inference the hybrid follows
its encoder and does not exceed it; among the GLUE tasks, a datastore beats a
trained linear classifier only on paraphrase detection
(Section~\ref{sec:benchmarks}).
\end{itemize}

\section{Background and related work}
\label{sec:related}

Memory-based learning stores training examples and classifies new cases by
their similarity to stored ones \citep{daelemans2005mbl}. IGTree
\citep{daelemans1997igtree} compresses such a memory into a decision tree: the
features, here the four preceding tokens, are ordered by how informative they
are about the class, and the tree stores, per path, the distribution of next
tokens observed after that context. A lookup follows the path as far as it
matches and returns the distribution at the deepest matching node, so an
unseen context falls back on a shorter one. The tree is trained in a single
pass %
with TiMBL \citep{daelemans2010timbl}.\footnote{Version 6.11 for the tree of the main
experiments and 6.10 for the trees of the learning curves,
\url{https://github.com/LanguageMachines/timbl}.}
\citet{vandenbosch2025olifant} train such models on up to hundreds of millions
of tokens as language models, and \citet{vandenbosch2026green,vandenbosch2026session}
use them as draft models in speculative decoding \citep{leviathan2023speculative}.

Several earlier works have integrated nearest-neighbour classification into language modelling. \citet{khandelwal2020generalization} 
interpolate a trained language model with
a nearest-neighbour search over its own hidden states, and report lower
perplexity without further training. Follow-up work addresses the cost of the
search, by compressing and pruning the datastore and by skipping retrieval
when it is not needed \citep{he2021efficient}, or by following pointers between
consecutive datastore entries \citep{alon2022retomaton}.
\citet{xu2023why} analyse where the gain comes from and find, among other
things, that approximate search does not hurt and may help. Continuous cache
models \citep{grave2017continuouscache} apply the same idea to the recent
history of a document. Timing in this line of work is reported for a GPU that
runs the network next to many CPU cores that run the search:
\citet{he2021efficient} measure 277 tokens per second for the original
nearest-neighbour model and 1,835 for their fastest variant on 32 cores and a
GPU, against 3,847 for the network alone. Retrieval is thus an addition that
makes a strong predictor slower. Our system differs in its aim and its
proportions. The memories are the predictor, the network is as small as it can
be, and its output layer is never applied in full; the aim is not the lowest
perplexity but the best accuracy inside a fixed time budget on one core, where
the hybrid is faster than its network alone.

Counts over token sequences have been combined with neural language models
before. \citet{liu2024infinigram} interpolate a neural model with an
$n$-gram model of unbounded order, backed by a suffix array over trillions of
tokens, and report large reductions in perplexity; a lookup takes tens to
hundreds of milliseconds. Our tree is the small and fast end of that range: a
fixed four-token window, held in main memory, answered in 0.03\ms.

Computing the output layer for a subset of the vocabulary is an established
way to speed up neural models on CPUs. In machine translation the subset is
chosen per sentence from the words of the source sentence
\citep{lhostis2016vocabulary}. For language models,
\citet{chen2018screen} train a small screening model that maps the hidden
state to a cluster of candidate words and compute the exact output scores
within that cluster, timed on a single CPU thread, and
\citet{zhang2018fgd} treat the search for the highest-scoring words as a
nearest-neighbour search in a graph over the output vectors. We do not claim
the restriction itself as new. What differs is that the candidates 
are not predicted from the output layer's own behaviour by a trained
component, but are the proposals of two memories that are consulted anyway
and that carry evidence of their own, so the restricted output layer serves
as a third voter and not as an approximation of the full one.
Section~\ref{sec:subms} includes a screening model as a baseline.

\section{System}
\label{sec:system}

\begin{figure}[t]
\centering
\begin{tikzpicture}[
  font=\footnotesize,
  box/.style={draw, rounded corners=2pt, align=center, inner sep=4pt, minimum height=9.5mm},
  mem/.style={box, fill=orange!14},
  net/.style={box, fill=blue!9},
  io/.style={box, fill=black!6},
  lab/.style={font=\scriptsize, inner sep=1.5pt},
  time/.style={font=\scriptsize\itshape, text=black!65},
  arr/.style={-{Stealth[length=4.5pt]}, line width=0.5pt}]
\node[io]  (ctx)  at (0,0)       {Context\\$w_{t-4}\,\ldots\,w_{t-1}$};
\node[mem] (tree) at (5.7,1.9)   {Tree memory\\last four tokens};
\node[net] (enc)  at (2.6,-1.9)  {Encoder step\\newest piece};
\node[mem] (knn)  at (5.7,-1.9)  {Vector memory\\64 nearest keys};
\node[net] (head) at (5.7,0)     {Output layer\\candidate rows only};
\node[io]  (mix)  at (9.8,0)     {Weighted\\sum};
\node[io]  (out)  at (12.0,0)    {Next\\token $w_t$};
\node[time, above=0pt of tree] {0.03\,ms};
\node[time, below=0pt of enc]  {0.41\,ms};
\node[time, below=0pt of knn]  {0.21\,ms};
\node[time, anchor=south west] at ([xshift=2mm]head.north) {0.03\,ms};
\node[time, anchor=north west] at ([xshift=1mm]mix.south) {0.08\,ms};
\draw[arr] (ctx.north) |- (tree.west);
\draw[arr] (ctx.south) |- (enc.west);
\draw[arr] (enc) -- node[lab, above] {query $h$} (knn);
\draw[arr] (enc.north) |- node[lab, above, pos=0.75] {$h$} (head.west);
\draw[arr] (tree) -- node[lab, left] {top token} (head);
\draw[arr] (knn) -- node[lab, left] {values} (head);
\draw[arr] (tree.east) -| node[lab, above, pos=0.25] {relative frequencies} node[lab, left, pos=0.8] {$\times\,0.2$} (mix.north);
\draw[arr] (knn.east) -| node[lab, below, pos=0.25] {neighbour votes} node[lab, left, pos=0.8] {$\times\,0.6$} (mix.south);
\draw[arr] (head) -- node[lab, above] {probabilities} node[lab, below] {$\times\,0.2$} (mix);
\draw[arr] (mix) -- (out);
\end{tikzpicture}
\caption{One prediction step of the hybrid. The two memories (orange) each
propose next tokens: the tree from the last four tokens, the vector memory
from the encoder's hidden state $h$. Their proposals form a list with an average of 32
candidates, and the encoder's output layer (blue) is applied to those
candidates only. The three scores are summed with fixed weights. Times are
means per token for the Pythia 14M system with four clusters on one CPU core
and add up to 0.76\,ms; weights are those of that system.}
\label{fig:system}
\end{figure}
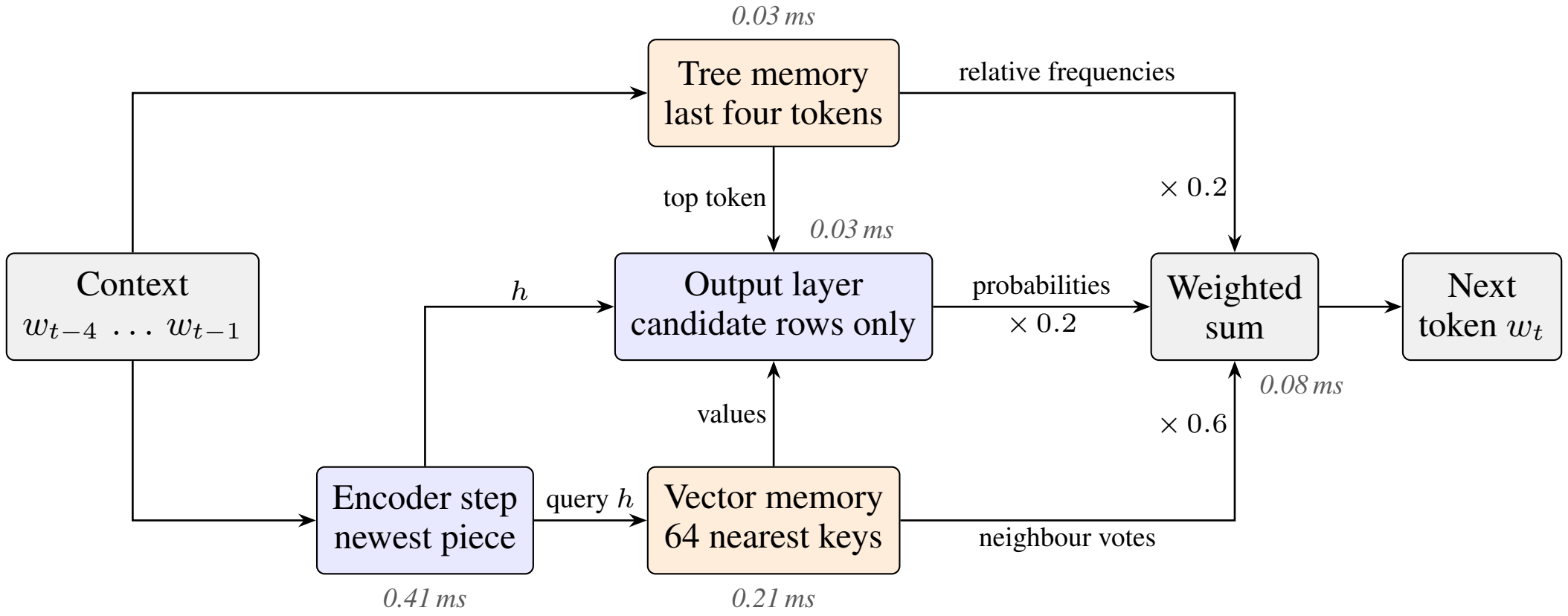

The predictor has three sources of evidence: a tree over the four preceding
tokens, a vector memory searched with the hidden state of a small transformer,
and that transformer's output layer applied to a short list of candidates.
Figure~\ref{fig:system} shows how they are combined in one prediction step.

All systems predict tokens of the Mistral tokenizer \citep{mistral2023}, which
has a vocabulary of 32,000 word pieces. The transformer has its own tokenizer,
that of GPT-NeoX, with a vocabulary of about 50,000. We feed it each Mistral
piece separately, so that every Mistral piece boundary is also a boundary in the
transformer's input. Nearly all pieces in running text are also single tokens in
this larger vocabulary: one Mistral piece corresponds to 1.004 transformer tokens
on average. Left to itself, the transformer's tokenizer would use about 10\%
fewer tokens for the same text.

The IGTree is trained with TiMBL on windows of four tokens and the token that
follows. TiMBL is not used at prediction time. We store the trained tree in flat
arrays and follow the same path from the root with our own code, finding each
branch by binary search. The predictions are the same as those of TiMBL, which we
checked on 20,000 contexts. A lookup
is about ten times faster than through TiMBL's Python interface with full distributions, and the tree takes 6.2\,GB of memory, against 30\,GB in TiMBL 7.0.

The vector memory is built with a frozen encoder, a Pythia model
\citep{biderman2023pythia} with 14, 31 or 70 million parameters. It is run over
the training text once, in PyTorch\footnote{Version 2.7.0, \url{https://pytorch.org}.} with the Transformers
library.\footnote{Version 5.1.0, \url{https://github.com/huggingface/transformers}.} For each
position we store the hidden state after the final layer normalisation at the
last transformer token of the preceding piece, the \emph{key}, together with
the piece that followed, the \emph{value}. At prediction time the current
hidden state is the query, and the 64 nearest keys by Euclidean distance are
retrieved. The keys are held in a FAISS index
\citep{johnson2019billion,douze2024faiss}\footnote{Version 1.16.0, \url{https://github.com/facebookresearch/faiss}.} of the inverted-file type: keys are
grouped into 65,536 clusters, a query is compared only with the keys of the
few clusters nearest to it, and each key is stored with 8 bits per dimension.
The nearest clusters are found with a graph index \citep{malkov2020hnsw}. The
keys were computed with 16-bit floating-point numbers; recomputing 20 million
of them with 32 bits changed the accuracy of the neighbours' vote by less than
0.1 points. The
number of clusters visited per query is the main setting that trades search
time for accuracy. Each neighbour votes for its value with weight
$\exp(-(d_i-d_1)/T)$, where $d_i$ is its squared distance and $d_1$ that of
the nearest neighbour. The temperature $T$ sets how quickly votes lose weight
with distance. It is one constant per system, set to 0.3 times the typical
squared distance between a query and its eight nearest neighbours (averaged
over the eight, then the median over all queries).

A language model obtains its prediction by multiplying the hidden state with
an output matrix that has one row per vocabulary item, about 50,000 rows for
Pythia. For the smallest model this product is two thirds of the cost of a
step. We apply only the rows of the candidate tokens: the distinct values of
the 64 neighbours and the tree's top token, about 32 candidates on average. A
candidate that spans several transformer tokens is represented by its first.
The scores are normalised over the candidates. The hidden state is the one
already computed as the search key, so this step adds about 0.025\ms.

The final score of a candidate is a weighted sum of the tree's relative
frequency, the neighbours' vote and the output layer's probability, and the
highest-scoring candidate is predicted. The three weights are chosen on a grid
with steps of 0.1 by cross-fitting: the evaluation documents are split in two
halves, and each half is scored with the weights that are best on the other.
For the 14M system both halves select 0.2 for the tree, 0.6 for the
neighbours and 0.2 for the output layer.

One step of the per-token loop consists of a tree lookup, one transformer step on the newest piece
with cached attention states, one search, and the combination. The transformer
step runs in ONNX Runtime,\footnote{Version 1.19.2, \url{https://github.com/microsoft/onnxruntime/releases/tag/v1.19.2}.} a library that executes trained neural
networks with little overhead per call. It uses 32-bit floating-point numbers,
leaves out the output layer, and has an attention cache that grows in tiers so
that short contexts do not pay for long ones.

\section{Experimental setup}
\label{sec:setup}

The memories are built from a sample of FineWeb-edu
\citep{lozhkov2024fineweb-edu}: 195,537 documents, 216.5 million Mistral
tokens. The tree used in the main experiments is trained on all of it. The
vector datastore holds the first 500 tokens of every document, 83.7 million
keys. Evaluation uses 542 documents, truncated to 500 tokens, with 227,418
scored positions. They are the first 542 documents of a
separate validation file of the same corpus, which was never part of the
training text. We checked the separation directly. No evaluation document
recurs as a whole among the training documents, but some passages do: 2,022 of
the scored positions (0.9\%), in 30 documents, lie in a stretch of at least 32
tokens that also occurs word for word in the training text. Most of these
stretches are standard website text, such as licence notices, citation lines
and fixed introductions. The memories predict most of these positions correctly,
so we also report accuracies without them. Timed runs use the first 200 of these documents, up to 400
tokens each, 71,277 positions.

Our main measure of quality is next-token accuracy: the fraction of positions
at which the top prediction equals the token in the text. For plain Pythia
models, of which the tokens differ from Mistral pieces, a prediction counts as correct
when it equals the first transformer token of the true piece; this favours the
plain models slightly. We report perplexity in
Appendix~\ref{app:ppl} as a secondary measure: it rewards a well-spread
probability distribution, whereas a predictor that proposes tokens is judged by
its top choice. All systems are deterministic and are scored
once. Treating positions as independent, the standard error of an accuracy is
at most 0.2 points on the 71,277 positions of the timed runs and 0.1 points on
the full evaluation set.

All timings are taken on one core of an AMD EPYC 7313P server with 128\,GB of
memory, with the process pinned to that core and every library limited to one
thread. A timed run processes each document token by token: it predicts the
next token, then feeds the true token (``forced'' runs, which also give
accuracy), or feeds its own prediction after a prompt of 32 tokens
(``generation'' runs). The time per token includes all four steps of the loop.

Energy is read from the processor's running energy counter (RAPL;
\citealp{khan2018rapl}) around each run and divided by the number of timed
tokens. The counter covers the whole processor package, including its 15 idle
cores, which draw about 53\,W together. We therefore report two figures: the
package energy per token, which is what the machine uses while it does nothing
else, and the energy net of idle power, which is what the work adds.

\section{Under one millisecond}
\label{sec:subms}

\begin{table}[t]
\caption{Systems timed end to end on one CPU core (71,277 positions). Clusters:
clusters visited per search. Energy is for the whole processor package. The
hybrid around Pythia 70M uses keys projected to 256 dimensions
(Section~\ref{sec:beyond}). Screened: the output layer restricted by a trained
screening model, our re-implementation of \citet{chen2018screen}, mean of two
passes. Accuracies are those of the timed run; ``no copies'' leaves out the 696
positions in passages that also occur in the training text
(Section~\ref{sec:setup}).}
\label{tab:timed}
\centering
\small
\begin{tabular}{lrrrrr}
\toprule
System & Clusters & Accuracy & No copies & ms per token & mJ per token \\
\midrule
IGTree alone            & --- & 0.262 & 0.257 & 0.022 & 1.5 \\
\midrule
Plain Pythia 14M        & --- & 0.251 & 0.251 & 1.189 & 74.1 \\
Screened 14M, 32 candidates  & --- & 0.240 & 0.240 & 0.415 & 25.9 \\
Screened 14M, 512 candidates & --- & 0.247 & 0.247 & 0.425 & 26.6 \\
Hybrid, Pythia 14M      & 1   & 0.325 & 0.320 & 0.670 & 42.4 \\
Hybrid, Pythia 14M      & 4   & 0.333 & 0.328 & 0.759 & 47.8 \\
\midrule
Plain Pythia 31M        & --- & 0.276 & 0.276 & 3.096 & 224.8 \\
Hybrid, Pythia 31M      & 1   & 0.341 & 0.337 & 1.350 & 84.3 \\
Hybrid, Pythia 31M      & 4   & 0.351 & 0.347 & 1.559 & 97.8 \\
Hybrid, Pythia 31M      & 8   & 0.354 & 0.349 & 1.814 & 114.4 \\
\midrule
Plain Pythia 70M        & --- & 0.295 & 0.295 & 7.796 & 613.3 \\
Hybrid, Pythia 70M      & 1   & 0.357 & 0.353 & 4.269 & 316.4 \\
Hybrid, Pythia 70M      & 4   & 0.366 & 0.362 & 4.514 & 331.9 \\
Hybrid, Pythia 70M      & 8   & 0.369 & 0.365 & 4.817 & 352.8 \\
\bottomrule
\end{tabular}
\end{table}

Table~\ref{tab:timed} lists the timed systems. The hybrid built around Pythia 14M
predicts the next token with an accuracy of 0.333 at a mean of 0.759\ms{} per
token when four clusters are visited per search; 99.3\% of the tokens take
less than one millisecond, and the 99th percentile is 0.956\ms. Visiting one
cluster lowers the time to 0.670\ms{} at an accuracy of 0.325. In generation,
where the system continues its own output, the mean is 0.663\ms{} per token,
about 1,500 tokens per second on one core.

The time divides as follows at four clusters: 0.414\ms{} for the transformer
step, 0.207\ms{} for the search, 0.099\ms{} for combining the candidates
including the output layer, and 0.034\ms{} for the tree. The transformer step
costs more than half of the budget even for a model of 14 million parameters,
which is why a larger encoder cannot meet the bar: one step of Pythia 31M
takes about 1.0\ms{} on this core.

Four comparisons contextualize the result further. First, the tree alone scores 0.262, so the
vector memory and the output layer add 7.1 points to it. Second, the same
Pythia 14M run as a plain language model scores 0.251 on the same documents
and takes 1.189\ms: the hybrid is 8.2 points more accurate and 36\% faster,
because it never multiplies with the full output matrix. Third, plain Pythia
70M, with five times the parameters, scores 0.295 at 7.796\ms: the hybrid is
3.8 points more accurate at a tenth of the time. Copied passages explain little
of this. Without them every system with a memory loses about half a point and
the plain models lose nothing, which leaves the hybrid 7.7 points ahead of
Pythia 14M and 3.3 points ahead of Pythia 70M.

A fourth comparison isolates what the memories contribute beyond speed. We
re-implemented the screening model of \citet{chen2018screen} for Pythia 14M: a
linear layer assigns the hidden state to a cluster, each cluster has a fixed
set of candidate tokens, and the exact output scores are computed for that set
only (Appendix~\ref{app:screen}). In the timed loop
(Table~\ref{tab:timed}) screening removes nearly all of the output layer's
cost: a token takes 0.42\ms, little more than the transformer step alone,
which is faster than our hybrid and uses about half its energy. The accuracy,
however, stays just below that of the plain model (0.240 and 0.247 against
0.251), as expected, since screening approximates the full output layer and
cannot exceed it. In sum, the one-millisecond bar by itself can be met without any
memory. The memories do add 8.6 to 9.3 points of accuracy for the extra
0.33\ms{} that the search, the tree and the combination take.

We also measured what the output layer contributes. With four clusters visited, the two memories alone predict 32.1\% of the tokens correctly. Letting the encoder's output layer score their candidates as well raises this to 33.3\%, and adds only about 0.025\ms{} per token.
On the full evaluation set of
227,418 positions the hybrid scores 0.336, and applying the complete output
layer instead of the candidate rows would give 0.338: restricting the output
layer to the candidates costs almost nothing.

\section{Beyond the millisecond}
\label{sec:beyond}

Giving up the one-millisecond bar, we also tried larger encoders: we built the
same 83.7-million-key datastore with Pythia 31M (keys of 256 dimensions) and Pythia 70M (512 dimensions). On the full
evaluation set and with four clusters visited, accuracy rises from 0.336
(14M) to 0.354 (31M) and 0.372 (70M); without copied passages, from 0.332 to
0.350 and 0.368. The gain of each hybrid over its own
encoder is nearly constant, at 7.8, 7.2 and 7.1 points: in this range a better
encoder does not make the memories redundant. Table~\ref{tab:timed} shows the
corresponding timed systems. Every hybrid is more accurate, faster and cheaper
in energy than the plain model it is built around, and the hybrid around
Pythia 31M at 1.56\ms{} is 5.6 points more accurate than plain Pythia 70M at
7.80\ms.

Visiting more clusters helps, with diminishing returns. For Pythia 31M on the
full evaluation set, accuracy is 0.345, 0.354, 0.357 and 0.360 at 1, 4, 8 and
32 clusters, while the search takes 0.16, 0.35, 0.59 and 2.03\ms, respectively. Four
clusters capture most of the gain.

The cost of a search grows with the number of dimensions of the keys. For
Pythia 70M the search took 1.07\ms{} at four clusters. Projecting the keys to
256 dimensions with a principal component analysis in front of the index cuts
this to 0.39\ms{} and halves the index from 44 to 22\,GB, at a loss of 0.1 to
0.2 points; Table~\ref{tab:timed} reports this variant.

\begin{figure}[t]
\centering
\includegraphics[width=0.82\linewidth]{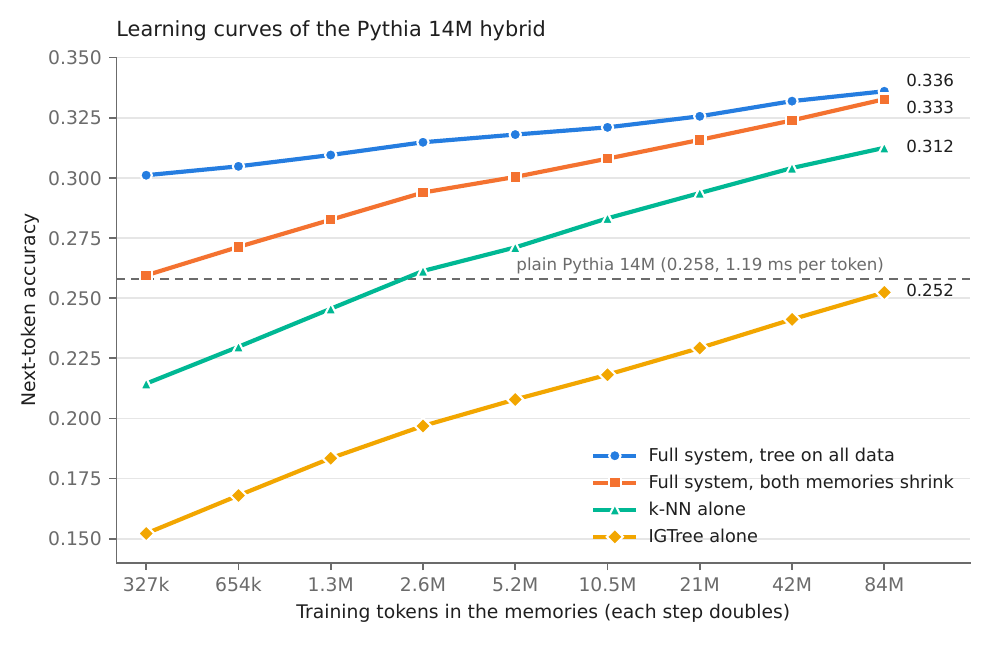}
\caption{Next-token accuracy of the Pythia 14M hybrid as a function of the
number of training tokens in its memories (227,418 test positions, four
clusters visited per search). \emph{Tree on all data}: only the vector
datastore shrinks; the IGTree keeps its full 216.5M training examples.
\emph{Both memories shrink}: the IGTree is trained on exactly the examples in
the datastore. \emph{k-NN alone} and \emph{IGTree alone} are the two memories
on their own, trained on the same shrinking data. The dashed line is plain
Pythia 14M, which takes 1.19\ms{} per token on one processor core. Every point
of both full-system curves runs at 0.69 to 0.76\ms{} per token on one core.}
\label{fig:learning-curves}
\end{figure}

Figure~\ref{fig:learning-curves} shows how the Pythia 14M hybrid depends on
the amount of text in its memories. We halve the datastore eight times, from
83.7 million keys to 327 thousand, and halve the number of clusters with it so
that a cluster holds about 1,280 keys at every size. In one curve the tree
keeps all its training data; in the other the tree is retrained at every size
on exactly the examples in the datastore, so that both memories shrink
together.

None of the curves levels off. Each memory on its own gains 1.0 to 1.6
points per doubling of its data. With both memories shrinking, the full system
gains about 1.2 points per doubling at the small end and 0.7 to 0.9 at the
large end, and the last doubling still adds 0.9 points (0.8 without copied
passages). The time per token is
between 0.69 and 0.76\ms{} at every size, because the number of keys compared
per search is held constant: more data costs memory, not time. The memory
needed ranges from about 60\,MB for the smallest system (a 45\,MB index and a
15\,MB tree) to 14\,GB for the largest (11.4\,GB and 2.5\,GB).

Two further observations follow from the curves. With only 327 thousand
tokens in both memories, the hybrid already matches plain Pythia 14M (0.260
against 0.258) at 0.69\ms{} against 1.19\ms. The tree's extra training
text matters little once the vector memory is large: a tree trained on the
datastore's 83.7 million examples instead of all 216.5 million is 1.0 point
worse on its own, but the system loses only 0.3 points.

\section{Benchmarks}
\label{sec:benchmarks}

\begin{table}[t]
\caption{Zero-shot benchmarks. BLiMP: accuracy on grammatical minimal pairs,
mean of the 35 of its 67 paradigms that LightEval includes. CBT: Children's Book Test, common nouns and named entities,
ten choices, 2,500 items each (standard error 0.010); each candidate is
scored as the continuation of the text up to the gap. The hybrids are the
systems of Table~\ref{tab:timed}, with 83.7 million keys and four clusters
visited.}
\label{tab:bench}
\centering
\begin{tabular}{lrrr}
\toprule
System & BLiMP & CBT nouns & CBT entities \\
\midrule
IGTree alone                          & 0.589 & 0.274 & 0.245 \\
\midrule
Hybrid 14M, no output layer           & 0.576 & 0.424 & 0.424 \\
Hybrid 14M                            & 0.648 & 0.540 & 0.522 \\
Plain Pythia 14M                      & 0.678 & 0.564 & 0.546 \\
\midrule
Hybrid 31M, no output layer           & 0.575 & 0.430 & 0.427 \\
Hybrid 31M                            & 0.653 & 0.613 & 0.569 \\
Plain Pythia 31M                      & 0.693 & 0.638 & 0.597 \\
\midrule
Hybrid 70M, no output layer           & 0.584 & 0.439 & 0.436 \\
Hybrid 70M                            & 0.680 & 0.662 & 0.621 \\
Plain Pythia 70M                      & 0.737 & 0.700 & 0.650 \\
\bottomrule
\end{tabular}
\end{table}
Every hybrid predicts the next token better than its own encoder. The ordering
reverses on benchmarks that test knowledge of grammar and the
use of long contexts, which we ran with LightEval\footnote{Version 0.13.0, \url{https://github.com/huggingface/lighteval}.} (Table~\ref{tab:bench}). On BLiMP
\citep{warstadt2020blimp}, where a system must give the grammatical member of
a sentence pair the higher probability, the two memories without the output
layer score 0.58, ten points below plain Pythia 14M, although they are seven
points better at predicting the next token. The nearest-neighbour memory adds
nothing here: IGTree alone scores 0.59. On the Children's Book Test
\citep{hill2016cbt}, where a system must choose among ten candidates the word
that was removed from the sentence following a passage of twenty sentences,
the nearest-neighbour memory does help, from 0.27 for IGTree alone to 0.42 on
common nouns. But the result hardly depends on the encoder that produced the
keys (0.42 to 0.44), and it stays 12 to 26 points below the plain encoders.
We traced the deficit to the
retrieval: the information is present in the hidden state (a linear probe
recovers grammatical number with an accuracy of 0.96 to 1.00), but the
nearest neighbours by Euclidean distance follow the most recent tokens, not
the earlier word that decides agreement. Adding the output layer on the
candidates recovers most of the gap (for Pythia 14M, 0.648 on BLiMP and 0.540
on CBT nouns) but never exceeds the
encoder: every hybrid stays two to six points below its own encoder on all
three tests. %

We also tested our systems on GLUE \citep{wang2019glue}, a collection of
sentence classification tasks. Without any training on these tasks, all our systems score near chance or give every item the same label, so this test does not distinguish them. We therefore used GLUE to ask a different question: can a memory of labelled examples serve as a classifier? A frozen encoder turns every training example into a vector, and a test example receives the label (or, for STS-B, the score) that prevails among its nearest training examples. The number of neighbours and their weighting are chosen by cross-fitting on the validation set.
The reference is a linear classifier
trained on the same vectors, with its own cross-fitted settings
(Table~\ref{tab:glue} in Appendix~\ref{app:glue}). The datastore wins clearly on one task, the detection
of duplicate questions (QQP), by 4 to 8 points at each of the three encoder sizes. On
sentiment (SST-2) the two are close, with the linear classifier ahead for two
of the three encoders. The datastore loses by 5 to 14 points on the inference
tasks. The datastore also barely improves with a larger encoder,
while the linear classifier does. Both findings agree with the diagnosis
above: nearest neighbours reward surface similarity, which is what a
duplicate question has and what an entailment does not.

\section{Energy}
\label{sec:energy}

The energy cost of language technology is a concern in its own right
\citep{strubell2019energy,schwartz2020green}. Table~\ref{tab:timed} gives the energy per token for the whole processor
package. Energy follows time closely, because the package draws about 62\,W
while one core works and 53\,W while none does. The Pythia 14M hybrid uses
47.8\mj{} per token, against 74.1\mj{} for plain Pythia 14M and 613.3\mj{} for
plain Pythia 70M. Net of idle power the figures are 6.5\mj, 11.1\mj{} and
200.3\mj: the hybrid adds about 9\,W to the idle machine, while the plain
70M model adds 26\,W, because its large output matrix causes far more memory
traffic per token. The tree alone uses 1.5\mj{} per token (0.22\mj{} net).

To have a comparison with a GPU, we ran the three plain Pythia models on an NVIDIA A100 (40\,GB) in a cloud
notebook,\footnote{PyTorch 2.14.1 and Transformers 5.22.1.} on the same 200 documents and 71,277 positions as the timed runs
above, in two ways. \emph{Token by token} is the generation setting: one
forward pass per token with cached attention states, as in our CPU loop.
\emph{Whole documents} is the scoring setting: complete documents are passed
through the model in batches, so that all positions are computed at once.
Energy is read from the GPU's own counter and excludes the host machine, so
it is a lower bound. Table~\ref{tab:gpu} gives the results; accuracy is
identical to the CPU runs (0.2506, 0.2756 and 0.2948).

\begin{table}[t]
\caption{Plain Pythia on an A100 GPU, 32-bit precision. Energy is for the GPU
only; whole documents are scored in batches of 64; the last column subtracts its idle draw of 54\,W. The CPU rows repeat
Table~\ref{tab:timed}, with energy for the whole processor package.}
\label{tab:gpu}
\centering
\small
\begin{tabular}{llrrr}
\toprule
System & Setting & ms/token & mJ/token & mJ net of idle \\
\midrule
Pythia 14M, GPU & token by token & 4.625 & 261.4 & 9.7 \\
Pythia 31M, GPU & token by token & 4.647 & 269.0 & 15.7 \\
Pythia 70M, GPU & token by token & 4.712 & 283.0 & 26.1 \\
Pythia 14M, GPU & whole documents & 0.0025 & 0.58 & 0.45 \\
Pythia 31M, GPU & whole documents & 0.0040 & 1.05 & 0.84 \\
Pythia 70M, GPU & whole documents & 0.0073 & 2.19 & 1.79 \\
\midrule
Pythia 14M, CPU core & token by token & 1.189 & 74.1 & 11.1 \\
Pythia 14M hybrid, CPU core & token by token & 0.759 & 47.8 & 6.5 \\
\bottomrule
\end{tabular}
\end{table}

The two settings point in opposite directions. Token by token, the GPU needs
about 4.7\,ms per token whatever the model size, six times as long as the
hybrid on one CPU core, and it draws its idle power for all of that time:
261\mj{} per token against 47.8\mj. Models this small leave the GPU waiting;
the time goes to the fixed cost of launching each step from the host, not to
computation, and a faster host or a compiled runtime would lower it. When
whole documents are scored in batches, the GPU is about 300 times faster per
token than the hybrid and uses about one eightieth of the energy. The
sub-millisecond result is therefore a statement about generation, where
tokens are produced one at a time; for scoring existing text in bulk, a GPU
remains far ahead.

We repeated the timed loop for the Pythia 14M hybrid on a desktop machine, a
Mac Studio (Apple M1 Max, 32\,GB RAM), with the same index, tree and
documents, on a single thread, which
this operating system does not allow us to pin to a core. Accuracy is the same as on the server (0.333
with four clusters). Time per token is lower: 0.57\,ms with four clusters
(99.6\% of tokens under 1\,ms) and 0.46 to 0.48\,ms in free generation, over
2,000 tokens per second. The hybrid again saves a third of the time
against its encoder; whether it saves energy here is not settled (Appendix~\ref{app:mac}).

\section{Limitations}
\label{sec:limitations}

The gains reported here are gains in next-token accuracy on running text.
They do not transfer to benchmarks of grammatical knowledge, reading
comprehension or inference, where the hybrid at best equals its encoder. We
have not evaluated the quality of generated text; for nearest-neighbour
language models, gains in perplexity have been found not to carry over to
open-ended generation \citep{wang2023knnlm}. The
memories are large: the sub-millisecond system at full size needs 18\,GB of
main memory, although the learning curves show that much smaller memories
already beat the plain encoder. The encoder was trained on far more text than
is in the memories, so the learning curves describe how much memory data the
hybrid needs, not what a system built from that data alone would do. Timings come from two machines and one runtime, and all text is English.
The screening baseline is our own re-implementation, trained on two million
keys; a better-tuned one would come closer to the plain model's accuracy but
cannot pass it. The components use different tokenizers. This is a realistic case, but one shared
tokenizer would likely be more efficient: the encoder would read text split as in
its training, and in fewer tokens. Finally, the evaluation text
comes from the same source as the memories. In a check on encyclopaedic text the
hybrid kept a smaller lead over its encoder, and we have not tested more distant
domains such as legal or medical text.

\section{Conclusion}

One millisecond on one CPU core is enough for a next-token predictor that is
more accurate than a plain transformer language model five times the size of
the one it contains. The recipe is to let two memories propose and a very
small network choose: a tree over the last four tokens and a nearest-neighbour
search over stored hidden states nominate a few dozen candidates, and the
network's output layer is applied to those alone. Speed alone does not need
the memories, since a screened output layer is faster still; accuracy within
the budget does. The same construction around
larger encoders gives more accuracy for more time, always ahead of the plain
encoder on accuracy, time and energy, and it improves steadily with more data
at no cost in time. The memories do not provide the graded,
long-distance knowledge that grammatical and inferential benchmarks ask for;
there the encoder remains the limit. For generating one token at a time, the
setting of an interactive text predictor, the hybrid on one CPU core is faster
and cheaper per token than the same small models on a data-centre GPU. Next-token prediction at this
level thus needs no accelerator, and more text in a memory improves it
without a larger network.

\bibliographystyle{plainnat}
\bibliography{olifant_vector}

\begin{thebibliography}{29}
\providecommand{\natexlab}[1]{#1}
\providecommand{\url}[1]{\texttt{#1}}
\expandafter\ifx\csname urlstyle\endcsname\relax
  \providecommand{\doi}[1]{doi: #1}\else
  \providecommand{\doi}{doi: \begingroup \urlstyle{rm}\Url}\fi

\bibitem[Alon et~al.(2022)Alon, Xu, He, Sengupta, Roth, and
  Neubig]{alon2022retomaton}
Uri Alon, Frank Xu, Junxian He, Sudipta Sengupta, Dan Roth, and Graham Neubig.
\newblock Neuro-symbolic language modeling with automaton-augmented retrieval.
\newblock In \emph{Proceedings of the 39th International Conference on Machine
  Learning}, volume 162 of \emph{Proceedings of Machine Learning Research},
  pages 468--485. PMLR, 2022.

\bibitem[Biderman et~al.(2023)Biderman, Schoelkopf, Anthony, Bradley, O'Brien,
  Hallahan, Khan, Purohit, Prashanth, Raff, Skowron, Sutawika, and van~der
  Wal]{biderman2023pythia}
Stella Biderman, Hailey Schoelkopf, Quentin~Gregory Anthony, Herbie Bradley,
  Kyle O'Brien, Eric Hallahan, Mohammad~Aflah Khan, Shivanshu Purohit,
  USVSN~Sai Prashanth, Edward Raff, Aviya Skowron, Lintang Sutawika, and Oskar
  van~der Wal.
\newblock Pythia: A suite for analyzing large language models across training
  and scaling.
\newblock In \emph{Proceedings of the 40th International Conference on Machine
  Learning}, volume 202 of \emph{Proceedings of Machine Learning Research},
  pages 2397--2430. PMLR, 2023.

\bibitem[Chen et~al.(2019)Chen, Si, Kumar, Li, and Hsieh]{chen2018screen}
Patrick~H. Chen, Si~Si, Sanjiv Kumar, Yang Li, and Cho-Jui Hsieh.
\newblock Learning to screen for fast softmax inference on large vocabulary
  neural networks.
\newblock In \emph{International Conference on Learning Representations}, 2019.
\newblock URL \url{https://openreview.net/forum?id=ByeMB3Act7}.

\bibitem[Daelemans and {Van den Bosch}(2005)]{daelemans2005mbl}
Walter Daelemans and Antal {Van den Bosch}.
\newblock \emph{Memory-Based Language Processing}.
\newblock Cambridge University Press, 2005.

\bibitem[Daelemans et~al.(1997)Daelemans, {Van den Bosch}, and
  Weijters]{daelemans1997igtree}
Walter Daelemans, Antal {Van den Bosch}, and Ton Weijters.
\newblock {IGTree}: Using trees for compression and classification in lazy
  learning algorithms.
\newblock \emph{Artificial Intelligence Review}, 11:\penalty0 407--423, 1997.

\bibitem[Daelemans et~al.(2010)Daelemans, Zavrel, {Van der Sloot}, and {Van den
  Bosch}]{daelemans2010timbl}
Walter Daelemans, Jakub Zavrel, Ko~{Van der Sloot}, and Antal {Van den Bosch}.
\newblock {TiMBL}: Tilburg memory-based learner, version 6.3, reference guide.
\newblock Technical Report ILK 10-01, ILK Research Group, Tilburg University,
  2010.

\bibitem[Douze et~al.(2024)Douze, Guzhva, Deng, Johnson, Szilvasy, Mazar{\'e},
  Lomeli, Hosseini, and J{\'e}gou]{douze2024faiss}
Matthijs Douze, Alexandr Guzhva, Chengqi Deng, Jeff Johnson, Gergely Szilvasy,
  Pierre-Emmanuel Mazar{\'e}, Maria Lomeli, Lucas Hosseini, and Herv{\'e}
  J{\'e}gou.
\newblock The {F}aiss library.
\newblock \emph{arXiv preprint arXiv:2401.08281}, 2024.

\bibitem[Grave et~al.(2017)Grave, Joulin, and
  Usunier]{grave2017continuouscache}
Edouard Grave, Armand Joulin, and Nicolas Usunier.
\newblock Improving neural language models with a continuous cache.
\newblock In \emph{5th International Conference on Learning Representations
  (ICLR 2017)}, 2017.

\bibitem[He et~al.(2021)He, Neubig, and Berg-Kirkpatrick]{he2021efficient}
Junxian He, Graham Neubig, and Taylor Berg-Kirkpatrick.
\newblock Efficient nearest neighbor language models.
\newblock In \emph{Proceedings of the 2021 Conference on Empirical Methods in
  Natural Language Processing}, pages 5703--5714, Online and Punta Cana,
  Dominican Republic, 2021. Association for Computational Linguistics.
\newblock \doi{10.18653/v1/2021.emnlp-main.461}.

\bibitem[Hill et~al.(2016)Hill, Bordes, Chopra, and Weston]{hill2016cbt}
Felix Hill, Antoine Bordes, Sumit Chopra, and Jason Weston.
\newblock The {G}oldilocks principle: Reading children's books with explicit
  memory representations.
\newblock In \emph{International Conference on Learning Representations}, 2016.

\bibitem[Jiang et~al.(2023)Jiang, Sablayrolles, Mensch, Bamford, Chaplot, {de
  las Casas}, et~al.]{mistral2023}
Albert~Q. Jiang, Alexandre Sablayrolles, Arthur Mensch, Chris Bamford,
  Devendra~Singh Chaplot, Diego {de las Casas}, et~al.
\newblock Mistral 7b.
\newblock \emph{arXiv preprint arXiv:2310.06825}, 2023.

\bibitem[Johnson et~al.(2021)Johnson, Douze, and J{\'e}gou]{johnson2019billion}
Jeff Johnson, Matthijs Douze, and Herv{\'e} J{\'e}gou.
\newblock Billion-scale similarity search with {GPU}s.
\newblock \emph{IEEE Transactions on Big Data}, 7\penalty0 (3):\penalty0
  535--547, 2021.
\newblock \doi{10.1109/TBDATA.2019.2921572}.

\bibitem[Khan et~al.(2018)Khan, Hirki, Niemi, Nurminen, and Ou]{khan2018rapl}
Kashif~Nizam Khan, Mikael Hirki, Tapio Niemi, Jukka~K. Nurminen, and Zhonghong
  Ou.
\newblock {RAPL} in action: Experiences in using {RAPL} for power measurements.
\newblock \emph{ACM Transactions on Modeling and Performance Evaluation of
  Computing Systems}, 3\penalty0 (2):\penalty0 1--26, 2018.
\newblock \doi{10.1145/3177754}.

\bibitem[Khandelwal et~al.(2020)Khandelwal, Levy, Jurafsky, Zettlemoyer, and
  Lewis]{khandelwal2020generalization}
Urvashi Khandelwal, Omer Levy, Dan Jurafsky, Luke Zettlemoyer, and Mike Lewis.
\newblock Generalization through memorization: Nearest neighbor language
  models.
\newblock In \emph{International Conference on Learning Representations}, 2020.

\bibitem[Leviathan et~al.(2023)Leviathan, Kalman, and
  Matias]{leviathan2023speculative}
Yaniv Leviathan, Matan Kalman, and Yossi Matias.
\newblock Fast inference from transformers via speculative decoding.
\newblock In Andreas Krause, Emma Brunskill, Kyunghyun Cho, Barbara Engelhardt,
  Sivan Sabato, and Jonathan Scarlett, editors, \emph{Proceedings of the 40th
  International Conference on Machine Learning}, volume 202 of
  \emph{Proceedings of Machine Learning Research}, pages 19274--19286. PMLR,
  23--29 Jul 2023.
\newblock URL \url{https://proceedings.mlr.press/v202/leviathan23a.html}.

\bibitem[L'Hostis et~al.(2016)L'Hostis, Grangier, and
  Auli]{lhostis2016vocabulary}
Gurvan L'Hostis, David Grangier, and Michael Auli.
\newblock Vocabulary selection strategies for neural machine translation.
\newblock \emph{arXiv preprint arXiv:1610.00072}, 2016.

\bibitem[Liu et~al.(2024)Liu, Min, Zettlemoyer, Choi, and
  Hajishirzi]{liu2024infinigram}
Jiacheng Liu, Sewon Min, Luke Zettlemoyer, Yejin Choi, and Hannaneh Hajishirzi.
\newblock Infini-gram: Scaling unbounded $n$-gram language models to a trillion
  tokens.
\newblock \emph{arXiv preprint arXiv:2401.17377}, 2024.
\newblock Published at COLM 2024.

\bibitem[Lozhkov et~al.(2024)Lozhkov, Ben~Allal, von Werra, and
  Wolf]{lozhkov2024fineweb-edu}
Anton Lozhkov, Loubna Ben~Allal, Leandro von Werra, and Thomas Wolf.
\newblock Fineweb-edu, 2024.
\newblock URL \url{https://huggingface.co/datasets/HuggingFaceFW/fineweb-edu}.

\bibitem[Malkov and Yashunin(2020)]{malkov2020hnsw}
Yu.~A. Malkov and D.~A. Yashunin.
\newblock Efficient and robust approximate nearest neighbor search using
  hierarchical navigable small world graphs.
\newblock \emph{IEEE Transactions on Pattern Analysis and Machine
  Intelligence}, 42\penalty0 (4):\penalty0 824--836, 2020.
\newblock \doi{10.1109/TPAMI.2018.2889473}.

\bibitem[Schwartz et~al.(2020)Schwartz, Dodge, Smith, and
  Etzioni]{schwartz2020green}
Roy Schwartz, Jesse Dodge, Noah~A. Smith, and Oren Etzioni.
\newblock Green {AI}.
\newblock \emph{Communications of the ACM}, 63\penalty0 (12):\penalty0 54--63,
  2020.
\newblock \doi{10.1145/3381831}.

\bibitem[Strubell et~al.(2019)Strubell, Ganesh, and
  McCallum]{strubell2019energy}
Emma Strubell, Ananya Ganesh, and Andrew McCallum.
\newblock Energy and policy considerations for deep learning in {NLP}.
\newblock In \emph{Proceedings of the 57th Annual Meeting of the Association
  for Computational Linguistics}, pages 3645--3650, Florence, Italy, 2019.
  Association for Computational Linguistics.
\newblock \doi{10.18653/v1/P19-1355}.

\bibitem[van~den Bosch(2026{\natexlab{a}})]{vandenbosch2026green}
Antal van~den Bosch.
\newblock Towards green text generation: Memory-based speculative decoding.
\newblock In \emph{Proceedings of the 19th International Natural Language
  Generation Conference (INLG 2026)}. Association for Computational
  Linguistics, 2026{\natexlab{a}}.

\bibitem[van~den Bosch(2026{\natexlab{b}})]{vandenbosch2026session}
Antal van~den Bosch.
\newblock Text speeding itself up: Recency and restraint in session-local
  drafting, 2026{\natexlab{b}}.
\newblock arXiv preprint arXiv:2611.19455.

\bibitem[{Van den Bosch} et~al.(2025){Van den Bosch}, {Risco Pat{\'o}n},
  Buij\-se, Berck, and {van Gompel}]{vandenbosch2025olifant}
Antal {Van den Bosch}, Ainhoa {Risco Pat{\'o}n}, Teun Buij\-se, Peter Berck,
  and Maarten {van Gompel}.
\newblock Memory-based language models: An efficient, explainable, and
  eco-friendly approach to large language modeling.
\newblock \emph{arXiv preprint arXiv:2510.22317}, 2025.

\bibitem[Wang et~al.(2019)Wang, Singh, Michael, Hill, Levy, and
  Bowman]{wang2019glue}
Alex Wang, Amanpreet Singh, Julian Michael, Felix Hill, Omer Levy, and
  Samuel~R. Bowman.
\newblock {GLUE}: A multi-task benchmark and analysis platform for natural
  language understanding.
\newblock In \emph{International Conference on Learning Representations}, 2019.

\bibitem[Wang et~al.(2023)Wang, Song, Drozdov, Garimella, Manjunatha, and
  Iyyer]{wang2023knnlm}
Shufan Wang, Yixiao Song, Andrew Drozdov, Aparna Garimella, Varun Manjunatha,
  and Mohit Iyyer.
\newblock {kNN-LM} does not improve open-ended text generation.
\newblock In \emph{Proceedings of the 2023 Conference on Empirical Methods in
  Natural Language Processing}, pages 15023--15037, Singapore, 2023.
  Association for Computational Linguistics.
\newblock \doi{10.18653/v1/2023.emnlp-main.929}.

\bibitem[Warstadt et~al.(2020)Warstadt, Parrish, Liu, Mohananey, Peng, Wang,
  and Bowman]{warstadt2020blimp}
Alex Warstadt, Alicia Parrish, Haokun Liu, Anhad Mohananey, Wei Peng, Sheng-Fu
  Wang, and Samuel~R. Bowman.
\newblock {BLiMP}: The benchmark of linguistic minimal pairs for {E}nglish.
\newblock \emph{Transactions of the Association for Computational Linguistics},
  8:\penalty0 377--392, 2020.
\newblock \doi{10.1162/tacl_a_00321}.

\bibitem[Xu et~al.(2023)Xu, Alon, and Neubig]{xu2023why}
Frank~F. Xu, Uri Alon, and Graham Neubig.
\newblock Why do nearest neighbor language models work?
\newblock In \emph{Proceedings of the 40th International Conference on Machine
  Learning}, volume 202 of \emph{Proceedings of Machine Learning Research},
  pages 38325--38341. PMLR, 2023.

\bibitem[Zhang et~al.(2018)Zhang, Wang, Liu, Gao, and He]{zhang2018fgd}
Minjia Zhang, Wenhan Wang, Xiaodong Liu, Jianfeng Gao, and Yuxiong He.
\newblock Navigating with graph representations for fast and scalable decoding
  of neural language models.
\newblock In \emph{Advances in Neural Information Processing Systems},
  volume~31. Curran Associates, Inc., 2018.

\end{thebibliography}

\appendix

\section{Perplexity of the memory-based systems}
\label{app:ppl}

A system is scored as a mixture of components, each of which assigns a
probability to the correct token at a position:
\begin{itemize}
\item a uniform distribution over the 32,000 tokens;
\item the tree, with one component for every node on the matching path, from
the root (the overall token frequencies) to the deepest matching node, each
giving the relative frequency of the token at that node;
\item the neighbours, with the vote of the 64 nearest keys at three
temperatures (0.3, 1 and 3 times the base temperature of
Section~\ref{sec:system});
\item the output layer. For the full output layer this is the encoder's
probability of the token, taken as the product over the encoder tokens of the
piece. For the output layer on the candidates only it is the probability
after normalising over the candidates, and zero when the correct token is not
a candidate.
\end{itemize}
The mixture weights are fitted with expectation maximisation, separately for
each depth at which the tree matches, on one half of the evaluation documents,
and applied to the other half; every position is scored with weights fitted on
the half it does not belong to. Perplexity is the exponential of the mean
negative log-probability over the same positions for all systems. Plain
language models are scored with their own output layer and need no mixture.
Plain Pythia 14M has a perplexity of 119.7 and plain Pythia 70M of 69.8.
The two memories together reach a perplexity of 78.2 with four clusters, and
the system as timed 73.1 (77.1 with one cluster, 71.0 with 32). What keeps it
short of plain Pythia 70M is coverage: the correct token is among the
candidates at 67\% of the positions, and at the others the candidates-only
output layer contributes nothing. With the full output layer, which costs the
time that the candidate list was introduced to save, the same mixture reaches
54.2. The mixture interpolates along the whole tree path, which the timed loop does
not do; the extra lookups are of the kind that the tree performs in
0.03\,ms.

\section{GLUE results}
\label{app:glue}

\begin{table}[h]
\caption{GLUE validation sets with frozen Pythia features: nearest-neighbour
classification over the full training set (k-NN) against a linear classifier
trained on the same features. Accuracy, except Pearson correlation for STS-B
and Matthews correlation for CoLA. WNLI is left out: its validation set has 71
items and is adversarial by construction, and no system beats the majority class
by more than noise.}
\label{tab:glue}
\centering
\begin{tabular}{lrrrrrr}
\toprule
 & \multicolumn{2}{c}{Pythia 14M} & \multicolumn{2}{c}{Pythia 31M} & \multicolumn{2}{c}{Pythia 70M} \\
Task & k-NN & linear & k-NN & linear & k-NN & linear \\
\midrule
QQP             & 0.794 & 0.714 & 0.791 & 0.728 & 0.800 & 0.756 \\
SST-2           & 0.696 & 0.742 & 0.737 & 0.722 & 0.747 & 0.768 \\
MRPC            & 0.694 & 0.706 & 0.686 & 0.718 & 0.674 & 0.765 \\
STS-B           & 0.409 & 0.438 & 0.347 & 0.540 & 0.393 & 0.580 \\
MNLI matched    & 0.410 & 0.490 & 0.426 & 0.523 & 0.446 & 0.549 \\
MNLI mismatched & 0.401 & 0.501 & 0.418 & 0.538 & 0.442 & 0.562 \\
QNLI            & 0.561 & 0.650 & 0.548 & 0.650 & 0.564 & 0.681 \\
RTE             & 0.491 & 0.523 & 0.516 & 0.542 & 0.502 & 0.560 \\
CoLA            & 0.090 & 0.079 & 0.061 & 0.112 & 0.068 & 0.169 \\
\bottomrule
\end{tabular}
\end{table}

\section{The screening baseline}
\label{app:screen}

Our re-implementation of the screening model of \citet{chen2018screen} works
on the hidden states of Pythia 14M. A linear layer scores $r$ clusters and the
hidden state is assigned to the highest-scoring one; each cluster has a fixed
set of candidate tokens. The cluster layer starts from spherical $k$-means.
It is then trained for six rounds in alternation with the candidate sets:
the sets are chosen by a greedy knapsack under a budget on the mean set size,
and the cluster layer is trained with the Gumbel-softmax straight-through
estimator on the cost of assigning a state to a cluster of which the set misses the
target, plus a penalty on the set size. Training uses two million datastore
keys labelled with the top token of the full output layer; 200,000 further
keys are held out. With 1,000 clusters and a mean of 32 candidates, the
number the memories propose, the screened model agrees with the full output
layer on 91\% of the held-out keys (85\% before training the cluster layer);
with 100 clusters and 512 candidates on 97\%. We ran six configurations
(100 or 1,000 clusters; 32, 128 or 512 candidates); their accuracies in the
timed loop lie between 0.221 and 0.247 and their times between 0.39 and
0.44\ms. Table~\ref{tab:timed} shows the best configuration at 32 candidates
and the most accurate one.

\section{Energy and plain models on the second machine}
\label{app:mac}

On the Mac Studio, the timed loop gives the following further results. The processor cores draw about 6 to 8\,W during the
run, which comes to 3.6 to 4.5\mj{} per token. This figure is the operating
system's estimate for the cores alone and cannot be set against the
whole-package figures of the server; it does show that the sub-millisecond
system runs within a few watts on consumer hardware. The plain models take
0.89\,ms (Pythia 14M), 1.80\,ms (31M) and 4.08\,ms (70M) per token on this
machine, at 4.7, 10.1 and 22.9\mj. Against its own encoder the hybrid saves
a third of the time; its energy is at most equal, a difference we do not
consider settled at this measurement precision.

\section{Use of AI assistance}
\label{app:ai}

This work was carried out with an AI coding assistant (Claude Code,
Anthropic). Under the direction of the author, the assistant wrote and ran
most of the experiment code, including the timing harness, the index
construction, the evaluation scripts and the re-implementation of the
screening baseline; it proposed some of the analyses; it searched the
literature and checked the bibliography against publishers' records; and it
drafted the text of this paper. The author set the research question and the
one-millisecond budget, chose the experiments, decided which claims the
results support, and revised the text. The numbers reported are read from the
logs of the runs, not generated by the assistant. The author takes full
responsibility for the content of the paper.

\end{document}